\pdfoutput=1
\documentclass[letterpaper]{article} 
\usepackage[preprint]{aaai2027}
\usepackage[hyphens]{url}  
\usepackage{graphicx} 
\usepackage{natbib}  
\usepackage{caption} 
\usepackage{algorithm}
\usepackage{algorithmic}
\usepackage{amsmath}
\usepackage{amsfonts}
\usepackage{newfloat}
\usepackage{listings}
\DeclareCaptionStyle{ruled}{labelfont=normalfont,labelsep=colon,strut=off} 
\floatstyle{ruled}
\newfloat{listing}{tb}{lst}{}
\floatname{listing}{Listing}

\usepackage{booktabs}

\title{Use Multi-Eyes: Enhancing Video Large Language Models for\\
Multi-View Collaborative Streaming Reasoning}
\author{
    Xiaohe Li\textsuperscript{\rm 1,2},
    Kaixin Zhang\textsuperscript{\rm 1,2,3,4},
    Zide Fan\textsuperscript{\rm 1,2,3,4}\corresponding,
    Jiahao Li\textsuperscript{\rm 1,2,3,4},
    Jie Huang\textsuperscript{\rm 1,2,3,4},
    Fangli Mou\textsuperscript{\rm 1,2},
    Yingyan Hou\textsuperscript{\rm 1,2},
    Yawen Deng\textsuperscript{\rm 1,2},
    Xinyu Zhao\textsuperscript{\rm 1,2,3,4}\corresponding,
    Lei Wang\textsuperscript{\rm 1,2,3,4}
}
\affiliations{
    \textsuperscript{\rm 1}Aerospace Information Research Institute, Chinese Academy of Sciences, Beijing 100094, China\\
    \textsuperscript{\rm 2}Key Laboratory of Target Cognition and Application Technology (TCAT), Beijing 100094, China\\
    \textsuperscript{\rm 3}University of Chinese Academy of Sciences, Beijing 101408, China\\
    \textsuperscript{\rm 4}School of Electronic, Electrical and Communication Engineering, University of Chinese Academy of Sciences, Beijing 101408, China\\
    lixiaohe@aircas.ac.cn
}

\begin{document}

\maketitle


\begin{abstract}
Streaming Video-LLMs offer a promising interface for traffic monitoring, mobile robotics, and collaborative perception, yet most are designed for a single video stream. In multi-camera settings, decisive evidence may emerge at different times across synchronized views. Direct concatenation increases visual-token usage and offers no explicit control over response timing. This setting requires reducing visual redundancy, determining when to answer, and organizing current and historical evidence within a fixed visual-token budget. We introduce \textbf{MV-StreamVQA} (\emph{Multi-View Streaming Video Question Answering}), a benchmark of 1,472 episodes annotated with query, evidence-reveal, and decision checkpoints to jointly evaluate cross-view reasoning and causal response timing. We further propose \textbf{VISTA} (\emph{View-collaborative Inference via Streaming Token Allocation}), a framework built around a frozen Video-LLM. VISTA combines motion-energy-based token selection with a spatial coverage reserve, a shared per-view binary response sentinel with only $4{,}097$ trainable parameters, and a fixed-budget scheduler that organizes current and historical evidence with explicit view and time identifiers. VISTA achieves 21.7\% Causal Episode Accuracy and 45.7\% Answer Accuracy, surpassing the strongest respective baselines by 3.3 and 7.6 percentage points. In a fixed-budget diagnostic, it approaches the uncompressed FullPrefix reference in accuracy with a $12.4\times$ reduction in answer-backbone visual tokens. A physical three-vehicle prototype achieves 82.0\% answer accuracy, demonstrating practical utility.
\end{abstract}

\section{Introduction}

Video large language models (Video-LLMs) increasingly reason while scenes unfold rather than after a complete clip is available. Online dialogue, persistent memory, and cache retrieval have extended Video-LLMs to causal streams~\citep{videollmonline,qian2024streaming,flashvstream,streamchat,rekv,zhao2026cogstream}, while proactive systems decide when to remain silent or respond~\citep{streambridge,dispider,lu2026aura}. Traffic monitoring, mobile robotics, and collaborative sensing require complementary views to overcome limited camera coverage.

A common adaptation concatenates observations from all cameras for cross-view reasoning~\citep{multiviewbench}. This increases token load, can obscure view and temporal provenance, and lacks explicit response timing. Recent benchmarks and efficiency studies highlight these challenges~\citep{crossvid,allangles,gameplayqa,triviewbench,omnisieve,xstream}. Yet integrating delayed cross-view evidence and dialogue history within a fixed visual-token budget remains underexplored.

\begin{figure*}[t]
    \centering
    \includegraphics[width=0.85\textwidth]{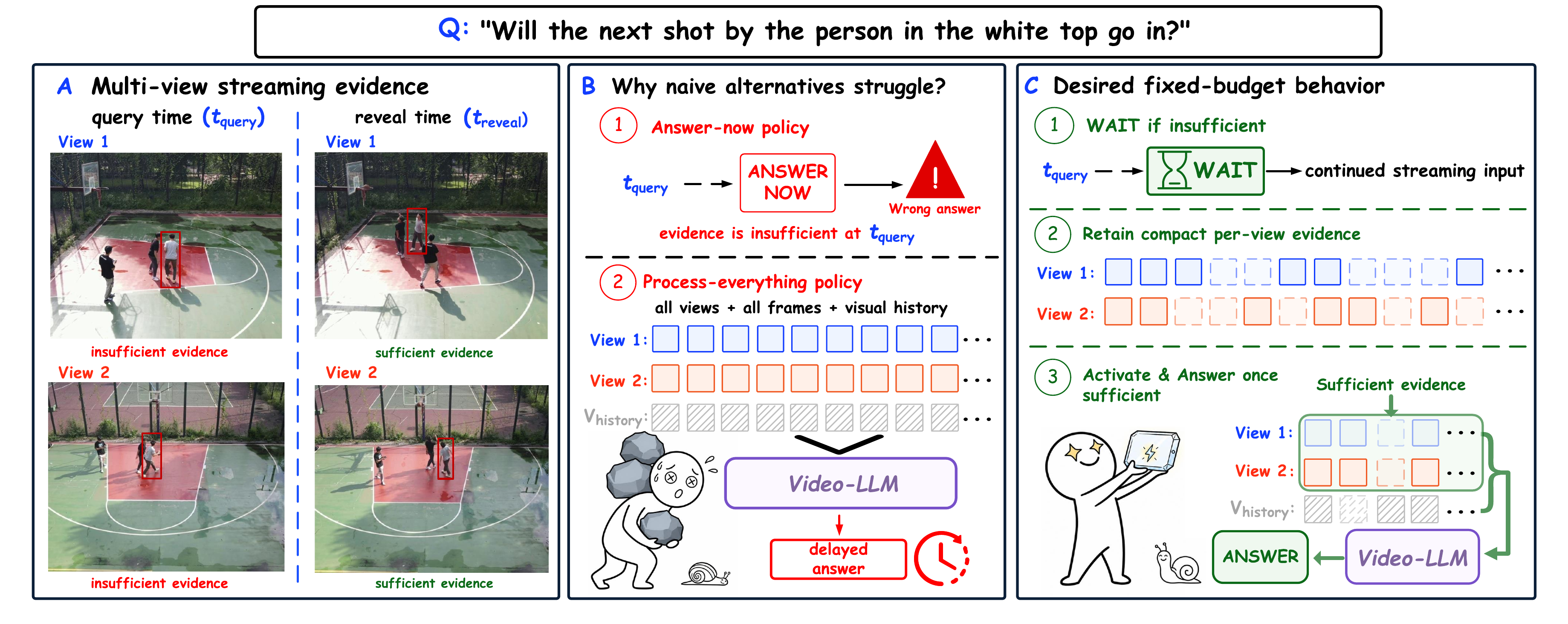}
    \caption{Motivation for multi-view streaming question answering. Decisive evidence may appear in one view, across views, or only later, requiring the system to decide when to answer and which evidence to retain.}
    \label{fig:motivation}
\end{figure*}

Extending a frozen Video-LLM to causal multi-view streams requires three coordinated operations (Figure~\ref{fig:motivation}). \emph{Acquisition} reduces redundancy before token accumulation. \emph{Activation} estimates when sufficient evidence is available to answer. \emph{Scheduling} packs view- and time-tagged current and historical evidence within a fixed visual-token budget.

We first introduce MV-StreamVQA, a benchmark for synchronized cross-view reasoning and evidence-timed responses. It comprises 1,472 episodes and 3,555 checkpoints across
41 scenes and 90 scene-view streams from
MDMOT~\citep{li2025fusiontrack}, M3Track~\citep{m3track},
and CityFlow~\citep{cityflow}. Questions require immediate answers or waiting for evidence to emerge.

We then propose VISTA (View-collaborative Inference via Streaming Token Allocation), a framework around a frozen Video-LLM answer backbone~\citep{qwen3vl}. Token-level Real-time Motion-Energy Selection (TRES) retains motion-salient tokens with a spatial coverage reserve. A shared Qwen3-VL-2B binary sentinel with $4{,}097$ trainable parameters estimates per-view readiness and triggers answering when any view crosses the response threshold. A fixed-budget scheduler packs view- and time-tagged current and historical evidence for joint reasoning. Neither answer-backbone retraining nor camera calibration is required.

Our contributions are threefold:
\begin{itemize}
    \item We introduce MV-StreamVQA for causal multi-view
    streaming question answering, covering immediate and
    future evidence, cross-view reasoning, multi-turn
    evaluation, and response timing.

    \item We propose VISTA, combining motion-guided
    acquisition, lightweight response activation, and
    fixed-budget scheduling around a frozen Video-LLM.

    \item VISTA improves Causal Episode Accuracy and
    Answer Accuracy by 3.3 and 7.6 percentage points,
    respectively, and approaches FullPrefix accuracy
    with a $12.4\times$ reduction in answer-backbone
    visual tokens in a fixed-budget diagnostic.
    We further evaluate VISTA on public single-view
    benchmarks and a physical three-vehicle prototype.
\end{itemize}

\section{Related Work}

\paragraph{Streaming Video-LLMs and response timing.}
Streaming Video-LLMs replace full-clip access with causal observation, online dialogue, compressed memory, and cache retrieval~\citep{videollmonline,flashvstream,streamchat,liu2024streamchat,rekv,zhao2026cogstream,streamforest,fluxmem,vista2026,selectstream}. Proactive systems further control when to answer~\citep{streambridge,dispider,lu2026aura}. These works primarily assume single-stream input. VISTA extends decoupled response activation to synchronized views, separating per-view readiness estimation from joint answer generation.

\paragraph{Multi-stream and multi-view reasoning.}
Cross-video and multi-view benchmarks assess evidence integration across videos and viewpoints~\citep{crossvid,allangles,gameplayqa,multiviewbench,triviewbench}. X-Stream evaluates online multi-stream understanding~\citep{xstream}, while OmniSieve and bird's-eye-view (BEV)-injected multimodal large language models (MLLMs) address synchronized driving cameras~\citep{omnisieve, bevinmllm}. MV-StreamVQA jointly evaluates cross-view reasoning and \textsc{wait}/answer decisions at annotated query and reveal checkpoints.

\paragraph{Token compression and collaborative sensing.}
Token merging and pruning reduce visual computation~\citep{tome,fastv,fan2026flashvid}, while streaming methods must also respect causality and constrain visual memory~\citep{timechatonline,hicom,streamingtom,fluxmem,rekv,vistallm,omnisieve}. Collaborative sensing exploits complementary camera evidence under bandwidth constraints~\citep{cityflow,m3track,where2comm}, and video MLLMs provide reusable frozen reasoning backbones~\citep{llavaonevision,internvl35,internvideo25,videollama3,qwen3vl}. VISTA unifies query-agnostic acquisition, response activation, and query-conditioned scheduling of current and historical evidence within a fixed answer-side visual budget.

\section{MV-StreamVQA: Task and Benchmark}
\label{sec:task-benchmark}

Conventional multi-view and multi-stream video question answering
(video-QA) benchmarks typically evaluate answers after a fixed set
of views or clips is available~\citep{crossvid,allangles,multiviewbench,triviewbench,xstream}. MV-StreamVQA instead requires models to reason over synchronized causal streams and decide \emph{whether to answer now or wait for more evidence}. A target may not yet be visible in another view, or a future event may not yet have occurred. An answer before the annotated reveal is scored as a premature response.

\paragraph{Synchronized multi-view streaming QA.}
An episode $e$ consists of a scene-specific view set $\mathcal{V}_e$ and synchronized streams
\begin{equation}
\mathcal{X}_e=\{X_e^v\}_{v\in\mathcal{V}_e},\qquad
X_e^v=\{x_{e,t}^v\}_{t=1}^{T_e},
\end{equation}
with shared frame index $t$. A query $q_e$ is issued at $t_e^q$ with four candidate options $\mathcal{O}_e=\{A,B,C,D\}$ and correct answer $y_e$. At checkpoint $\tau \geq t_e^q$, the model receives the full causal prefix
$\mathcal{X}_e^{\leq\tau} = \bigcup_{v\in\mathcal{V}_e}\{x_{e,t}^v : t\leq\tau\}$,
and emits one action from $\{\textsc{wait}, A, B, C, D\}$; frames beyond $\tau$ are unavailable.

Each episode has a reveal checkpoint $t_e^r$ at which the answer becomes visually determinate. For cumulative or interval-supported questions, this is the final checkpoint of the annotated window:
\begin{equation}
g_e(\tau)=
\begin{cases}
\textsc{wait}, & t_e^q\leq\tau<t_e^r,\\
y_e, & \tau\geq t_e^r.
\end{cases}
\label{eq:mvstream-target}
\end{equation}
Real-time (RT) questions have $t_e^r=t_e^q$ and require an option immediately. Future-evidence (FA) questions require a \textsc{wait} action before the reveal. Each question receives the complete synchronized view set, but decisive support may lie in one view, multiple views, or a cross-view temporal transition; the support set is not revealed to the model.

\paragraph{Benchmark construction.}

MV-StreamVQA is constructed from MDMOT~\citep{li2025fusiontrack},
M3Track~\citep{m3track}, and CityFlow~\citep{cityflow}.
As these datasets provide tracking sequences rather than QA
annotations, we reorganize them into synchronized scene-level
view groups and construct causal questions from verified object,
event, and cross-view evidence. Sentinel adaptation data are
separately annotated and share no scenes or streams with the
evaluation benchmark. MV-StreamVQA contains 480 RT and 992 FA
episodes across seven task categories: Multi-view Counting (MVC),
Cross-view Re-identification (ReID), Scene-State Recognition
(SSR), Event/Attribute Anticipation (EA), Progressive Cross-view
Fusion (PCF), Streaming Event Counting (SEC), and Intent
Anticipation (IA). Additional construction details are provided
in the Appendix.

The construction follows a structured-evidence-first protocol:
model-assisted appearance annotations are verified by humans,
trajectories and state changes are segmented into temporal
events, and corresponding evidence is linked across views.
Questions, answer options, evidence spans, and reveal
checkpoints are derived from these verified records,
independently of model-specific selection or response policies.

\begin{table}[t]
\centering
\scriptsize
\begin{tabular}{@{}lr@{}}
\toprule
Unit & Count \\
\midrule
Evaluation episodes & 1,472 \\
Scenes & 41 \\
Unique scene--view streams & 90 \\
Two-view / three-view episodes & 1,101 / 371 \\
Scored checkpoint decisions & 3,555 \\
\bottomrule
\end{tabular}
\caption{MV-StreamVQA composition. Each episode includes its complete synchronized view set.}
\label{tab:mvstream-summary}
\end{table}

\section{Method}
\begin{figure*}[t]
    \centering
    \includegraphics[width=0.82\textwidth]{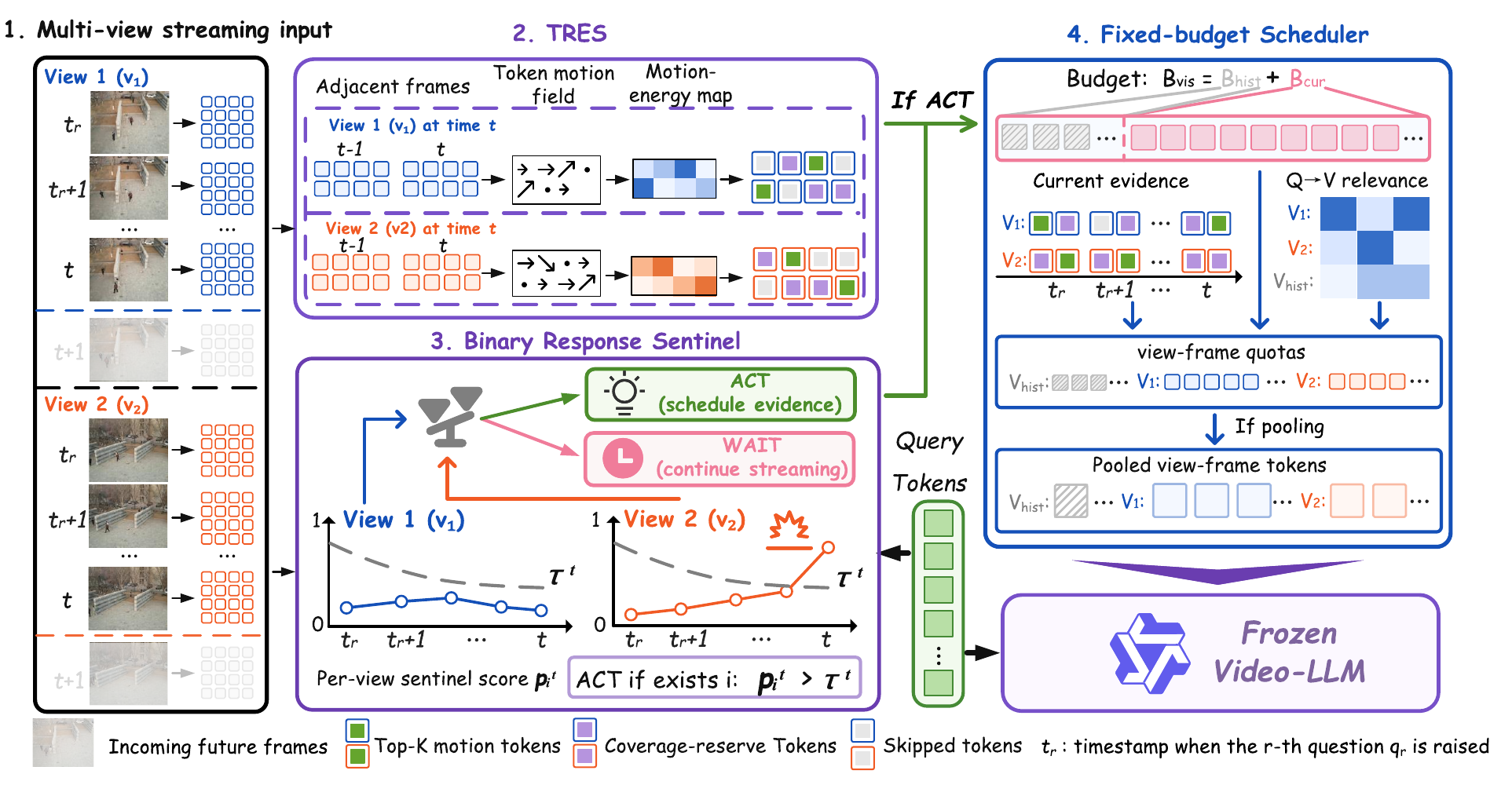}
    \caption{VISTA framework. A shared binary sentinel judges per-view readiness, and a fixed-budget scheduler routes view-time evidence to the frozen answer model.}
    \label{fig:vista-method}
\end{figure*}

VISTA (\emph{View-collaborative Inference via Streaming Token
Allocation}) extends a frozen Video-LLM to causal multi-view
streaming reasoning (Figure~\ref{fig:vista-method}).
Its design separates evidence acquisition, response activation,
and context scheduling, allowing the answer model to operate
on bounded, view-tagged evidence. TRES reduces visual redundancy
in each view-frame. A shared binary sentinel observes full-frame
evidence independently across views and triggers a response
once any view is ready. The scheduler then allocates a fixed
visual-token budget across current and historical evidence.

\paragraph{Problem setup.}
For view $i$ at synchronized time $t$, the frozen answer visual encoder produces
\begin{equation}
V_i^t=E_{\mathrm{ans}}(x_{i,t})=\{v_{i,t,p}\in\mathbb{R}^{d}:p\in\mathcal{P}\},
\label{eq:visual-grid}
\end{equation}

where $\mathcal{P}$ denotes the token-grid positions and
$|\mathcal{P}|$ is the number of answer-side visual tokens.
In parallel, the response sentinel uses a separate compact
stream $U_i^t=E_{\mathrm{sent}}(x_{i,t})$.
The two streams serve distinct purposes: $V_i^t$ provides
visual evidence for the frozen Video-LLM, while $U_i^t$
supports response readiness estimation and evidence routing.
The sentinel observes full-frame evidence independently of
TRES selection. Shared view, time, and image-plane coordinates
allow its attention scores to be projected onto answer-token
positions without mixing features from the two streams.

At turn $r$, question $q_r$ arrives at time $t_r$. At each checkpoint $t\geq t_r$, VISTA emits either \textsc{wait} or an answer option. Upon activation, the selected visual tokens satisfy
$|\hat{\mathcal{V}}_r|\leq B_{\mathrm{vis}}$, while the textual dialogue history remains uncompressed. The Qwen3-VL-8B answer backbone remains frozen~\citep{qwen3vl}.

\paragraph{TRES motion-guided acquisition.}
Multi-view streaming creates visual-token growth along both
time and view dimensions. TRES reduces answer-side visual
tokens after the frozen visual encoder~\citep{hicom}.
As a query-agnostic acquisition mechanism, it selects compact,
reusable evidence that can be cached and transmitted before
future questions are known. For token $p$ in view-frame
$(i,t)$, Lucas--Kanade flow~\citep{lucaskanade} gives
motion $u_{i,t}(p)$, and its salience is
\begin{equation}
s_{i,t}^{\mathrm{flow}}(p)=\|u_{i,t}(p)\|_2+
\lambda_{\nabla}\|\nabla u_{i,t}(p)\|_F .
\end{equation}
With budget $K=\lceil \eta_{\mathrm{tres}}|\mathcal{P}|\rceil$
and coverage fraction $\kappa$, TRES keeps the top motion
tokens plus a uniform reserve:
\begin{align}
\mathcal{S}^{\mathrm{mot}}_{i,t}
&=\operatorname{TopK}_{p\in\mathcal{P}}
(s_{i,t}^{\mathrm{flow}}(p),(1-\kappa)K),\nonumber\\
\mathcal{S}^{\mathrm{cov}}_{i,t}
&=\operatorname{Grid}(\mathcal{P},\kappa K),\qquad
\mathcal{S}_{i,t}=\mathcal{S}^{\mathrm{mot}}_{i,t}
\cup\mathcal{S}^{\mathrm{cov}}_{i,t}.
\end{align}
The union retains at most $K$ tokens due to possible overlap.
The coverage reserve complements motion salience by preserving
static regions for subsequent query-conditioned scheduling.
This yields the two-stage reduction
$|\mathcal{P}|\rightarrow|\mathcal{S}_{i,t}|\rightarrow k_i^t$.

\paragraph{Binary response sentinel.}
The response sentinel extends StreamBridge's decoupled
activation-token design~\citep{streambridge} to synchronized
multi-view streams. We replace the language-model head of
frozen Qwen3-VL-2B-Instruct~\citep{qwen3vl} with a binary
linear head $(w,b)$. Training only the activation token $a$
and binary head introduces $2{,}048+2{,}048+1=4{,}097$
trainable parameters.

The sentinel is trained as a binary readiness classifier
in one mixed stage using 6,000 StreamBridge~\citep{streambridge}
activation clips from WebVid-10M, Panda-70M, and
InternVid-10M~\citep{webvid,panda70m,internvid}, together
with 1,319 synchronized multi-view clips from
CityFlow~\citep{cityflow}, MDMOT~\citep{li2025fusiontrack},
and M3Track~\citep{m3track}.
The training set contains 5,400 StreamBridge clips and
1,188 multi-view clips, with the remaining 731 clips
reserved for validation. Multi-view training clips are
replayed five times per epoch, yielding 11,340 training
presentations per epoch. All adaptation data are
scene-disjoint from MV-StreamVQA.
Positive readiness labels are assigned to sampled,
reveal-constrained intervals for FA clips and only
to query frames for RT clips. We optimize unweighted
binary cross-entropy.

At each checkpoint $t\ge t_r$, the sentinel processes each view independently and receives the full-frame view stream through its own frozen visual encoder. With $\widetilde Z_i^\tau=\operatorname{Pool}_{\mathrm{sent}}(U_i^\tau)$, the per-view activation input is
\begin{equation}
\Xi_i^t=[\,\widetilde Z_i^{t_r};\ldots;\widetilde Z_i^{t};q_r;a\,],
\end{equation}
Each sentinel input contains only the visual prefix of the
corresponding view and the current question, without dialogue
history, other-view features, or view tags. Placing visual
tokens before the question allows question tokens to attend
to the visual prefix, while the activation token summarizes
question-conditioned readiness. Its final hidden state
$h_i^t$ gives $p_i^t=\sigma(w^\top h_i^t+b)$.
The trigger thresholds per-view scores independently:
\begin{align}
\tau_{\mathrm{act}}^t
&=\max(\tau_{\min},\tau_0-\eta_\tau(t-t_r)),\nonumber\\
\mathcal{A}^t
&=\{i\mid p_i^t>\tau_{\mathrm{act}}^t\},\nonumber\\
\mathrm{Act}^t
&=\mathbf{1}[|\mathcal{A}^t|>0].
\end{align}
If $\mathrm{Act}^t=0$, VISTA emits \textsc{wait}. Otherwise, it schedules context and answers. Independent thresholding lets a decisive view trigger immediately without fusing several weak per-view probabilities. Further training details are provided in the Appendix.

Any-view activation separates lightweight readiness
estimation from joint answer generation. The sentinel
learns question-conditioned readiness from labeled
evidence intervals. Upon activation, the frozen Video-LLM
receives scheduled multi-view evidence for cross-view
counting, re-identification, and progressive fusion.

\begin{table*}[!t]
    \centering
    \scriptsize
    \setlength{\tabcolsep}{2.5pt}
    \begin{tabular}{@{}l *{14}{r}@{}}
    \toprule
    & \multicolumn{4}{c}{Real-Time Visual Understanding}
    & \multicolumn{5}{c}{Future-Evidence QA}
    & \multicolumn{3}{c}{Timing}
    & \multicolumn{1}{c}{Streaming}
    & \multicolumn{1}{c}{Answer} \\
    \cmidrule(lr){2-5}\cmidrule(lr){6-10}\cmidrule(lr){11-13}\cmidrule(lr){14-14}\cmidrule(lr){15-15}
    Model
    & MVC$\uparrow$ & ReID$\uparrow$ & SSR$\uparrow$ & Avg.$\uparrow$
    & EA$\uparrow$ & PCF$\uparrow$ & SEC$\uparrow$ & IA$\uparrow$ & Avg.$\uparrow$
    & Wait Acc.$\uparrow$ & Premature$\downarrow$ & Late-Wait$\downarrow$
    & CEA$\uparrow$
    & Ans. Acc.$\uparrow$ \\
    \midrule
    \multicolumn{15}{l}{\emph{\textbf{Offline video MLLMs with fixed-frame sampling}}} \\
    \midrule
    InternVideo2.5-8B~\citep{internvideo25} & 24.7 & 27.9 & 30.8 & 27.8 & 46.5 & \underline{59.3} & \underline{30.3} & 45.1 & \underline{45.3} & 17.7 & 82.3 & 12.0 & 10.1 & 37.8 \\
    Qwen3-VL-8B~\citep{qwen3vl} & 26.0 & \underline{35.1} & 30.8 & 30.7 & 39.2 & 36.2 & 11.8 & 34.6 & 30.4 & 37.6 & 62.4 & 20.1 & 14.8 & 30.5 \\
    InternVL3.5-8B~\citep{internvl35} & 39.7 & 21.1 & 31.3 & 30.7 & \textbf{52.4} & \textbf{64.6} & 7.1 & \underline{50.6} & 43.7 & 10.1 & 89.9 & \textbf{5.8} & 10.9 & \underline{38.1} \\
    VideoLLaMA3-8B~\citep{videollama3} & 35.6 & 31.5 & 28.6 & 31.9 & 39.1 & 36.2 & 21.4 & \textbf{51.2} & 36.9 & 36.6 & 63.4 & 24.9 & 11.0 & 34.8 \\
    LLaVA-OneVision-1.5-8B~\citep{llavaonevision} & 28.3 & 32.4 & 32.2 & 31.0 & 46.5 & 56.1 & 13.3 & 41.8 & 39.4 & 37.4 & 62.6 & 20.1 & 12.6 & 35.8 \\
    LongVA~\citep{longva} & 21.9 & 27.4 & 34.1 & 27.8 & 32.0 & 24.7 & 8.9 & 20.9 & 21.6 & 36.9 & 63.1 & 24.7 & 11.7 & 24.3 \\
    \midrule
    \multicolumn{15}{l}{\emph{\textbf{Single-view streaming systems adapted to multi-view input}}} \\
    \midrule
    STREAMCHAT~\citep{streamchat} & 32.9 & 29.3 & 30.3 & 30.8 & 44.6 & \underline{59.3} & 23.2 & 46.8 & 43.4 & 12.4 & 87.5 & \underline{11.7} & 10.2 & 38.0 \\
    TimeChat-Online~\citep{timechatonline} & 34.2 & 25.2 & 34.1 & 31.2 & 35.8 & 54.7 & 27.1 & 42.6 & 40.1 & 60.7 & 39.3 & 40.2 & 17.5 & 36.2 \\
    VST-7B~\citep{videostreamingthinking} & \underline{41.0} & 30.2 & \underline{37.3} & \underline{36.2} & 39.1 & 37.0 & 28.6 & 47.8 & 38.1 & \textbf{76.4} & \textbf{23.6} & 32.5 & \underline{18.4} & 37.2 \\
    \midrule
    \textbf{\textsc{VISTA}-8B} & \textbf{44.2} & \textbf{39.8} & \textbf{42.3} & \textbf{42.1} & \underline{49.7} & 58.9 & \textbf{38.6} & 46.4 & \textbf{48.4} & \underline{65.2} & \underline{34.8} & 12.0 & \textbf{21.7} & \textbf{45.7} \\
    \bottomrule
    \end{tabular}
    \caption{MV-StreamVQA main comparison. Answer Accuracy (Ans. Acc.) averages the seven task categories and Causal Episode Accuracy (CEA) requires every checkpoint decision to be correct.}
    \label{tab:mv-main}
    \end{table*}

\paragraph{Fixed-budget context scheduling.}
After activation, VISTA splits the answer budget as $B_{\mathrm{vis}}=B_{\mathrm{cur}}+B_{\mathrm{hist}}$. Current-turn candidates are all TRES-retained answer-stream tokens since the question time,
\begin{equation}
\mathcal{C}_r=\{(i,\tau,p)\mid t_r\le\tau\le t^\star,\ p\in\mathcal{S}_{i,\tau}\},
\end{equation}
where $t^\star$ is the activation time or current checkpoint.
Pre-query visual evidence remains accessible through the
causal history, including for RT questions. The scheduler
ranks current candidates by coordinate-aligned
question-to-visual sentinel attention. Because sentinel calls are per-view, VISTA first normalizes attention within each view stream and then weights views by response probability:
\begin{equation}
g_{i,\tau,p}=\frac{p_i^{t^\star}}{\sum_jp_j^{t^\star}+\epsilon}
\cdot
\frac{\alpha^Q_{i,\tau,p}}{\sum_{\nu=t_r}^{t^\star}\sum_{u\in\mathcal{S}_{i,\nu}}\alpha^Q_{i,\nu,u}+\epsilon}.
\end{equation}
This gives query-conditioned priorities without an additional
scorer or answer-model call. View-frame importance is
$\omega_i^\tau=\sum_{p\in\mathcal{S}_{i,\tau}}g_{i,\tau,p}$.
The scheduler assigns frame quotas according to these
priorities, with a minimum quota for retained frames and
reserved capacity for current-time frames from activated views
whenever feasible. When the budget cannot accommodate all
view-frames, those with higher priorities are retained, with
ties resolved by recency. Within each selected view-frame,
attention-ranked grid pooling retains high-priority tokens
directly and averages the remaining tokens over coarse spatial
cells until the quota $k_i^\tau$ is met, preserving view and
temporal structure.

Historical turns are compressed at the turn level. VISTA keeps recent turns and older turns linked to the current query by structured entity, event, view-region, or task-thread metadata; if such metadata is unavailable, it falls back to a recency window. Visual quotas decay with age, and older unlinked turns may remain as text-only dialogue history when $B_{\mathrm{hist}}$ is tight. The final input $[q_r;G_{\mathrm{view}};H_{<r};\hat{\mathcal{V}}_{r}^{\mathrm{cur}};\hat{\mathcal{V}}_{r}^{\mathrm{hist}}]$ is passed to the frozen Video-LLM.

All learned adaptation remains outside the answer backbone: the sentinel learns response timing, TRES fixes acquisition before answer generation, and the scheduler exposes view/time tags rather than hiding observations inside one concatenated stream. This separation lets VISTA operate across two- or three-view episode sets without camera calibration or topology-specific fine-tuning.

\section{Experiments}
\label{sec:experiments}

We evaluate VISTA on MV-StreamVQA through baseline
comparisons, component ablations, and controlled analyses
of accuracy, response timing, and visual-token efficiency.
We further assess its applicability on public single-view
benchmarks and a physical multi-vehicle prototype.
Additional details appear in the Appendix.

\begin{figure*}[!t]
    \centering
    \includegraphics[width=0.96\textwidth]{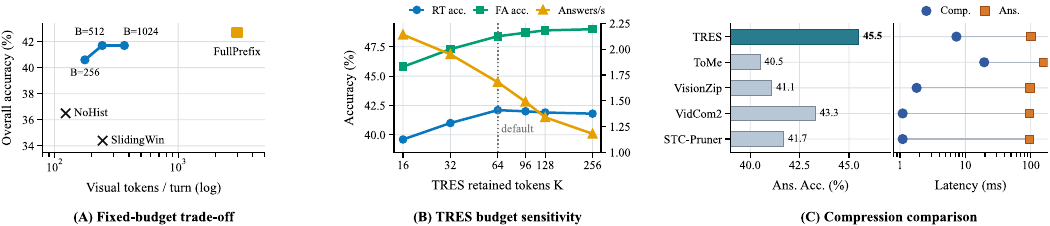}
    \caption{Accuracy--efficiency analyses.
    (A) VISTA approaches FullPrefix accuracy with far fewer
    answer-side visual tokens.
    (B) $K=64$ balances accuracy and throughput.
    (C) Compression comparison at a shared nominal budget.}
    \label{fig:tradeoff-summary}
\end{figure*}

\paragraph{Benchmark and metrics.}
MV-StreamVQA is a test-only benchmark with scene-disjoint
sentinel adaptation data. Main hyperparameters are selected
on independent validation data. VISTA and Qwen3-VL use
matching source-frame resolution and event-anchored 1-FPS
causal sampling.
Each question receives synchronized two- or three-view input and is evaluated causally: RT questions require an option at the query checkpoint, while FA questions require \textsc{wait} before reveal and an option afterward. We separate answer quality from streaming success. Let $\mathcal{T}=\{\mathrm{MVC,ReID,SSR,EA,PCF,SEC,IA}\}$. RT Avg. and FA Avg. are unweighted means within their task groups, while Answer Accuracy is

\begin{equation}
\mathrm{AnsAcc}=\frac{1}{|\mathcal{T}|}\sum_{c\in\mathcal{T}}\mathrm{Acc}_c,\quad |\mathcal{T}|=7.
\end{equation}
Here $\mathrm{Acc}_c$ measures option accuracy over
all answer-required checkpoints of task $c$.
A \textsc{wait} prediction at these checkpoints is
counted as incorrect for all methods. VISTA invokes
the answer backbone only upon activation.
Causal Episode Accuracy (CEA) additionally requires
the entire decision trajectory to be correct:
\begin{equation}
\mathrm{CEA}
=
\frac{1}{|\mathcal{E}|}
\sum_{e\in\mathcal{E}}
\mathbf{1}\!\left[
\forall \tau\in\mathcal{C}_e,\;
a_e(\tau)=g_e(\tau)
\right].
\end{equation}

Here $\mathcal{C}_e$ is the checkpoint set for episode $e$, and $a_e(\tau)$ and $g_e(\tau)$ are the predicted and ground-truth decisions. Thus, any premature answer before reveal or late wait after reveal makes the episode incorrect. For timing diagnostics, Wait Acc. is the pre-reveal fraction of correct \textsc{wait} outputs, Premature is the pre-reveal fraction of answer-option outputs, and Late-Wait is the answerable-checkpoint fraction that still outputs \textsc{wait}. This separation prevents degenerate policies from looking strong: immediate answering can inflate option accuracy after reveal while failing pre-reveal checkpoints, whereas an over-conservative model can obtain high Wait Acc. but lose CEA by waiting after the answer is available.

\paragraph{Compared systems.}

We compare VISTA with six offline video MLLMs using fixed-frame
sampling and three single-view streaming systems adapted to
synchronized multi-view inputs, as listed in
Table~\ref{tab:mv-main}. VISTA uses frozen Qwen3-VL-8B
for answer generation. Throughput comparisons are conducted
within the same diagnostic harness.

\paragraph{Main comparison.}

Table~\ref{tab:mv-main} shows that synchronized multi-view
streaming remains challenging for both offline video MLLMs
and single-view streaming systems. VISTA achieves 21.7 CEA
and 45.7 Ans. Acc., outperforming the strongest respective
baselines by 3.3 and 7.6 points. VISTA also surpasses the best respective baselines by 5.9 points on RT and 3.1 points on FA. VISTA also leads under answer-checkpoint-weighted accuracy, achieving 47.4\% compared with 44.6\% for the strongest baseline.
VISTA improves the balance between answer correctness and
response timing. Although VST achieves a higher Wait Acc.
of 76.4, it continues waiting at 32.5\% of answer-required
checkpoints. VISTA reduces Late-Wait to 12.0\% while
achieving higher answer accuracy, yielding the strongest
causal episode performance. These results demonstrate the
value of coordinating response activation with multi-view
evidence scheduling.

\begin{table}[!tpb]
\centering
\scriptsize
\setlength{\tabcolsep}{2.0pt}
\begin{tabular}{@{}lrrrrrr@{}}
\toprule
Variant & RT$\uparrow$ & FA$\uparrow$ & Ans.$\uparrow$ & Wait$\uparrow$ & Prem.$\downarrow$ & Late$\downarrow$ \\
\midrule
Full method & \textbf{42.1} & \textbf{48.4} & \textbf{45.7} & \textbf{65.2} & \textbf{34.8} & \underline{12.0} \\
w/o response sentinel & 39.8 & 36.5 & \underline{37.9} & \underline{0.0} & \underline{100.0} & \textbf{0.0} \\
Random single view & 35.7 & 40.6 & \texttt{--} & \texttt{--} & \texttt{--} & \texttt{--} \\
Shuffled view IDs & 39.8 & 42.7 & \texttt{--} & \texttt{--} & \texttt{--} & \texttt{--} \\
Removed view labels & \underline{40.5} & \underline{43.3} & \texttt{--} & \texttt{--} & \texttt{--} & \texttt{--} \\
\bottomrule
\end{tabular}
\caption{Key ablations on MV-StreamVQA. Dashes mark metrics not applicable to input-only variants.}
\label{tab:mechanism-ablation}
\end{table}

\paragraph{Fixed-budget trade-off.}
Figure~\ref{fig:tradeoff-summary}(A) isolates accumulated visual context on a 96-turn diagnostic (four scenes, 24 time-sorted rounds each). All strategies keep the same uncompressed text history $H_{<r}$ and differ only in historical visual-token management. FullPrefix reaches 42.7 Overall with 3,003 visual tokens/turn and 0.76 turns/s. The default VISTA setting, $B_{\mathrm{vis}}{=}512$, reaches 41.7 Overall with 243 visual tokens and 1.54 turns/s, corresponding to a
$12.4\times$ reduction in answer-backbone visual tokens
and a $2.0\times$ throughput improvement. Budgets of 256 and 1,024 achieve 40.6 and 41.7 accuracy with 176 and 367 tokens, respectively, supporting our default budget of 512 as an effective operating point.

\paragraph{TRES retention budget.}
Figure~\ref{fig:tradeoff-summary}(B) varies the retention count $K$ on the reported $16{\times}16$ token grid, where $K=256$ performs no position selection. The knee is $K=64$: relative to dense retention, it improves throughput from 1.18 to 1.68 answers/s, keeps FA within 0.6 points, and slightly improves RT. Larger budgets add little FA while reducing speed, whereas smaller budgets begin to lose answer quality.

Table~\ref{tab:mechanism-ablation} highlights the importance
of response timing and multi-view evidence organization.
Removing the sentinel leads to immediate answering
(0.0 Wait Acc., 100.0 Premature). Random single-view
input reduces RT and FA by 6.4 and 7.8 points, while
shuffling or removing view identifiers reduces FA by
5.7 and 5.1 points, respectively. These results highlight
the complementary roles of synchronized visual evidence,
explicit view provenance, and learned response activation.

\paragraph{Controlled compression.}
\label{sec:compression_comparison}

On 500 randomly sampled two-view multiple-choice questions,
we fix the samples, Qwen3-VL-8B backbone, nominal retention
budget $K=64$, and inference settings, varying only the
compressor: ToMe~\citep{tome}, VisionZip~\citep{visionzip},
VidCom2~\citep{vidcom2}, STC-Pruner~\citep{hicom}, or TRES.
All competing methods operate on the same visual-token
representations. Figure~\ref{fig:tradeoff-summary}(C) shows
that TRES achieves the highest answer accuracy of 45.5\%,
outperforming VidCom2 by 2.2 points and STC-Pruner,
VisionZip, and ToMe by 3.8, 4.4, and 5.0 points,
respectively. Answer-generation latency remains comparable
across compression methods, while TRES incurs a compression
cost of 7.3~ms/frame for optical-flow-guided selection.
The improved accuracy demonstrates the value of retaining
motion-salient and spatially distributed evidence under
a limited token budget.

\begin{table}[!tbp]
\centering
\scriptsize
\setlength{\tabcolsep}{3.5pt}
\begin{tabular}{@{}lrrrrr@{}}
\toprule
Subset & $n$ & Both & V1 & V2 & $\Delta$ \\
\midrule
Joint-evidence & 111 & \textbf{33.3} & 25.2 & \underline{27.0} & \textbf{$+6.3$} \\
View-specified & 33 & \underline{54.5} & 36.4 & \textbf{75.8} & $-21.3$ \\
Other two-view & 176 & \textbf{51.1} & \underline{46.0} & 44.9 & \underline{$+5.1$} \\
\midrule
Overall & 320 & \textbf{45.3} & 37.8 & \underline{41.9} & $+3.4$ \\
\bottomrule
\end{tabular}
\caption{Answer-time input views on 320 two-view questions. $\Delta=\mathrm{Both}-\max(\mathrm{V1},\mathrm{V2})$.}
\label{tab:multiview_ablation}
\end{table}

\paragraph{Controlled view input.}
\label{sec:multiview_effectiveness}
We isolate answer-time fusion using 320 randomly sampled two-view MV-StreamVQA questions and fix the Qwen3-VL-8B backbone, TRES with $K=64$, and all inference settings. The sole variable is the answer-backbone visual input: both views, View~1 only, or View~2 only. We compare both views against the better fixed single view, $\max(\mathrm{V1},\mathrm{V2})$, not a per-question oracle.

Table~\ref{tab:multiview_ablation} shows that both views improve overall accuracy from 41.9\% for the better fixed single view to 45.3\%. The gain is clearer on joint-evidence questions, where the answer depends on complementary information across views: both views improve over the better fixed single view by 6.3 points. This supports the claim that any-view activation controls when to answer without reducing answer inference to one view; after activation, the frozen answer backbone can use synchronized evidence from both views. The benefit is not universal~\citep{sun2026learning}. On view-specified questions, where the wording anchors the answer to one view, adding the other view substantially reduces accuracy, exposing cross-view interference in the frozen answer backbone.

\begin{figure}[!t]
    \centering
    \includegraphics[width=\columnwidth]{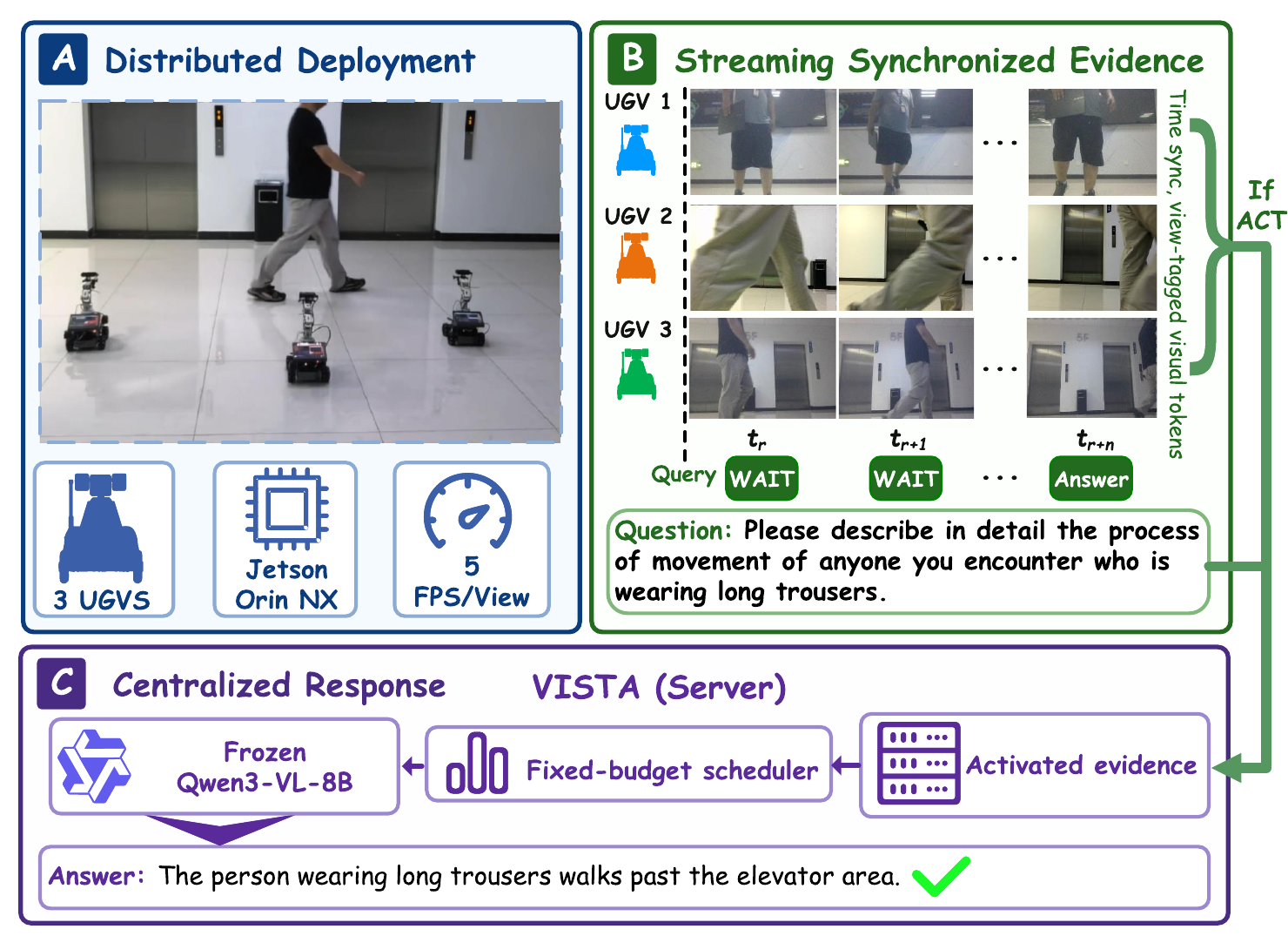}
    \caption{Three-vehicle physical evaluation with synchronized edge views and a server-side frozen answer model.}
    \label{fig:prototype-system}
\end{figure}

\begin{table}[!t]
\centering
\scriptsize
\setlength{\tabcolsep}{3.5pt}
\begin{tabular}{@{}lrrr@{}}
\toprule
Metric & Center & FullPrefix & \textbf{VISTA} \\
\midrule
\multicolumn{4}{@{}l}{\emph{Answer accuracy}} \\
RT (\%)$\uparrow$ & 70.4 & \underline{77.8} & \textbf{83.3} \\
FA (\%)$\uparrow$ & 61.1 & \underline{72.2} & \textbf{77.8} \\
CTX (\%)$\uparrow$ & 60.7 & \underline{71.4} & \textbf{82.1} \\
All (\%)$\uparrow$ & 66.0 & \underline{75.0} & \textbf{82.0} \\
\addlinespace[2pt]
\multicolumn{4}{@{}l}{\emph{Episode-level timing (\%)}} \\
On-time$\uparrow$ & 61.1 & \underline{72.2} & \textbf{83.3} \\
Premature$\downarrow$ & 22.2 & 16.7 & \textbf{11.1} \\
Late$\downarrow$ & 16.7 & \underline{11.1} & \textbf{5.6} \\
\addlinespace[2pt]
\multicolumn{4}{@{}l}{\emph{Efficiency}} \\
Answer latency (s)$\downarrow$ & \textbf{6.8} & 16.8 & \underline{13.2} \\
Visual tokens$\downarrow$ & \underline{1,001} & 3,003 & \textbf{243} \\
\bottomrule
\end{tabular}
\caption{Three-vehicle prototype results on 100 scripted
questions. CTX denotes context aggregation; All is micro
accuracy. FA episodes are classified as on-time, premature,
or late relative to the annotated reveal.}
\label{tab:prototype-results}
\end{table}

\paragraph{Physical UGV deployment.}
\label{sec:prototype}

Figure~\ref{fig:prototype-system} shows the indoor deployment. Three unmanned ground vehicles (UGVs), each equipped
with a Jetson Orin NX 16GB edge device, capture video
at approximately 5 FPS per view. Each edge device applies TRES with $K=64$ and a full-frame 2B 8-bit integer (INT8) response sentinel, then sends synchronized, view-tagged tokens over Wi-Fi to an RTX server running the frozen Qwen3-VL-8B answer model.

An operator issued 100 scripted text/voice questions from 10 classes at predefined route checkpoints. For example, one question asks whether an object observed on the floor truly blocks passage, requiring reconciliation across all three viewpoints. RT questions are scored at the query checkpoint, FA questions require \textsc{wait} until the reveal checkpoint, and dialogue history is preserved for multi-turn questions. The baselines replayed the same synchronized recordings, while physical latency was measured on the deployed edge/server path.
Table~\ref{tab:prototype-results} summarizes answer quality,
response timing, and deployment cost. VISTA achieves
82.0\% overall accuracy, outperforming FullPrefix (75.0\%)
and the center-view baseline (66.0\%). On CTX questions
requiring aggregation across time, dialogue, or vehicle
views, VISTA reaches 82.1\%, compared with 71.4\% and
60.7\%, respectively. VISTA also achieves an on-time
response rate of 83.3\%, with 11.1\% premature and
5.6\% late responses. VISTA uses 243 answer-side visual tokens with 13.2~s end-to-end latency, versus 3,003 tokens and 16.8~s
for FullPrefix in replay.

\paragraph{Public single-view transfer.}
We evaluate single-view transfer on OVO-Bench~\citep{ovobench} and StreamingBench~\citep{streamingbench} using their official metrics.

\begin{table}[t]
\centering
\scriptsize
\setlength{\tabcolsep}{2.2pt}
\begin{tabular}{@{}lrrrrr@{}}
\toprule
Model & OVO RT$\uparrow$ & OVO BT$\uparrow$ & OVO FA$\uparrow$
& OVO All$\uparrow$ & SB RT$\uparrow$ \\
\midrule
\multicolumn{6}{@{}l}{\emph{Offline Video MLLMs}} \\
InternVideo2.5 & 65.0 & \underline{46.5} & 48.2 & 53.3 & 68.9 \\
InternVL3.5 & 67.5 & 41.8 & \underline{54.5} & 54.6 & 74.1 \\
Qwen3-VL & 66.9 & 46.4 & \textbf{54.7} & \textbf{56.0} & 73.6 \\
VideoLLaMA3 & 63.5 & 43.5 & 51.7 & 52.9 & \underline{76.8} \\
LLaVA-OneVision & 64.2 & 41.4 & 49.1 & 51.6 & 73.3 \\
LongVA & 56.2 & 42.2 & 45.2 & 47.9 & 60.6 \\
\midrule
\multicolumn{6}{@{}l}{\emph{Online Video MLLMs}} \\
Flash-VStream & 28.4 & 27.4 & 45.1 & 33.6 & 23.2 \\
VideoLLM-online & 20.8 & 17.7 & \texttt{--} & \texttt{--} & 36.0 \\
Dispider & 54.6 & 36.1 & 34.7 & 41.8 & 67.6 \\
STREAMCHAT & \textbf{71.2} & \textbf{47.5} & 48.3 & \underline{55.7} & 75.2 \\
TimeChat-Online & 59.5 & 36.9 & 32.1 & 42.8 & 73.5 \\
VST & \underline{68.6} & 44.4 & 50.9 & 54.6 & \textbf{79.2} \\
\midrule
\textbf{VISTA-8B (ours)} & 65.8 & \textbf{47.5} & 53.9 & \underline{55.7} & 73.3 \\
\bottomrule
\end{tabular}
\caption{Public single-view transfer (\%). OVO-Bench reports real-time (RT), backward tracing (BT), forward active responding (FA), and macro average. StreamingBench (SB) RT is the real-time score.}
\label{tab:single-view-transfer}
\end{table}

Table~\ref{tab:single-view-transfer} shows that VISTA obtains 47.5 OVO BT, tying STREAMCHAT for the best result, while reaching 65.8 RT and 53.9 FA. Its FA score is 3.0 points above VST, and its 55.7 OVO All matches STREAMCHAT at the reported precision while trailing the best overall result by only 0.3 points. VISTA also reaches 73.3 RT on StreamingBench, comparable to Qwen3-VL (73.6) and TimeChat-Online (73.5), although below VST (79.2). These results suggest that the fixed-budget controller preserves useful historical evidence and transfers active responding effectively to a single stream, while leaving room to improve real-time perception.

\section{Conclusion}
We introduce MV-StreamVQA and VISTA for causal multi-view streaming QA with frozen Video-LLMs. VISTA treats multi-camera streaming as evidence management: TRES reduces view-frame tokens, a lightweight sentinel decides when to answer, and a fixed-budget scheduler packs view-tagged current and historical evidence. On MV-StreamVQA, VISTA reaches 21.7 CEA and 45.7 Ans. Acc., outperforming the strongest baseline by 3.3 and 7.6 points. Results under fixed-budget, public-transfer, and prototype settings support explicit timing and bounded context over concatenation.

\section*{Acknowledgments}

This research was funded by the Laboratory Research Fund of the National Key Laboratory of Space Target Awareness, Space Engineering University, under Grant STA2025ZCA0102.

\bigskip

\bibliography{aaai2027}


\end{document}